%% file: main.tex
\documentclass[10pt,twocolumn,letterpaper]{article}

\PassOptionsToPackage{table}{xcolor}
\usepackage{wacv}              

\usepackage{graphicx} 
\usepackage{rotating} 
\usepackage{adjustbox}

\usepackage{colortbl}

\definecolor{bestcolor}{RGB}{241,191,191}
\definecolor{secondcolor}{RGB}{242,216,179}

\usepackage{multirow}

\definecolor{wacvblue}{rgb}{0.21,0.49,0.74}
\usepackage[pagebackref,breaklinks,colorlinks,allcolors=wacvblue]{hyperref}

\def\wacvPaperID{1801} 
\def\confName{WACV}
\def\confYear{2027}

\title{AquaMamba: Physics-Guided Residual Learning for Underwater Image Enhancement}

\author{Shivarth Rai\\
{\tt\small raishivarth@gmail.com}
\and
Tejeswar Pokuri\\
{\tt\small tejeswarpokuri3@gmail.com }
}

\begin{document}
\maketitle
\input{sec/0_abstract}    
\input{sec/1_intro}

\input{sec/2_related_works}
\input{sec/4_methodology}

\input{sec/comparision_images}
\input{sec/5_experiments}

{
    \small
    \bibliographystyle{ieeenat_fullname}
    \bibliography{main}
}

\end{document}

%% file: sec/0_abstract.tex
\begin{abstract}

Underwater imagery suffers from severe degradation, including color distortion, low contrast, and blurred details. While recent State Space Models (SSMs) offer linear complexity and global receptive fields for image enhancement, they struggle in aquatic environments due to a lack of physical grounding and the spatial continuity problem, where continuous 1D scanning blurs sharp boundaries. In this paper, we propose AquaMamba, a novel architecture that reframes underwater restoration as physics-guided residual learning. To preserve structural integrity during continuous scanning, we introduce the Learnable Edge-Conditioned State Space (LECSS) block. By injecting structural priors into the discretization step, LECSS anisotropically resets the hidden state at physical object boundaries, preventing feature smearing across sharp depth discontinuities. Furthermore, our Latent Residual Estimation Block (LREB) provides physics-guided degradation residual estimation in latent space. To adaptively condition feature maps to the specific underwater scene, the Dynamic Feature Modulation (DFM) module leverages a hyper-network to translate environmental priors into dynamic scale and shift parameters. Extensive experiments demonstrate that AquaMamba achieves state-of-the-art restoration across multiple benchmark datasets while requiring just 6.23 GFLOPs and achieving sub-35ms inference latency.

\end{abstract}

%% file: sec/1_intro.tex
\section{Introduction}
Underwater imaging serves as the primary perceptual modality for ocean exploration, marine ecological monitoring, and the operation of autonomous underwater vehicles (AUVs) \cite{auv}. However, raw visual data captured in aquatic environments is rarely suitable for immediate use in downstream computer vision tasks. The objective of Underwater Image Enhancement (UIE) is to recover the true photometric and geometric properties of submerged scenes, a critical prerequisite for reliable high-level perception tasks such as seabed mapping and object detection

\begin{figure}[t] 
    \centering
    \includegraphics[width=0.9\columnwidth]{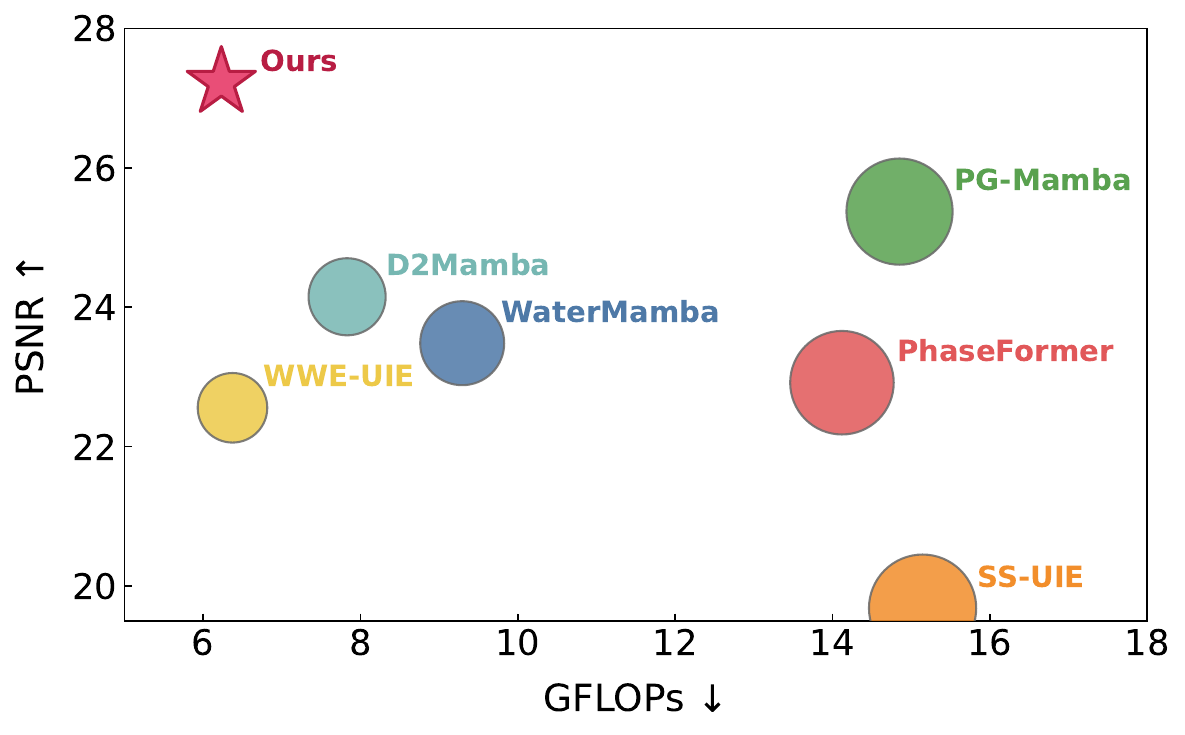}
    \caption{PSNR vs computational cost on UFO-120 dataset (circle size denotes GFLOPs). AquaMamba achieves state-of-the-art fidelity with the lowest computational overhead.}
    \label{fig:teaser_ufo}
\end{figure}

Unlike terrestrial environments, the unique optical properties of water fundamentally corrupt the quality of underwater imagery \cite{opticalproperties}. The degradation is governed by two primary optical phenomena: scattering and absorption. Scattering is caused by suspended particulates diffusing the trajectory of light, resulting in contrast degradation and blurring of high-frequency structural details. Simultaneously, water acts as a depth-dependent optical filter through wavelength-selective absorption. Longer wavelengths of the visible spectrum (such as red and orange) attenuate rapidly, while shorter wavelengths (blue and green) penetrate deeper. This causes the non-linear illumination decay and characteristic blue-green color shift that dominate underwater photography. Thus, recovering the clear image requires a structural understanding of the underlying optical physics.


To mathematically formalize these degradation effects, we adopt the classic underwater image formation model \cite{imagingmodel1, imagingmodel2}:
\begin{equation}
I_c(x) = J_c(x)t_c(x) + B_c(1 - t_c(x))
\label{eq:1}
\end{equation}
where $I_c(x)$ is the observed degraded pixel, $J_c(x)$ is the true clear scene radiance, $t_c(x)$ is the transmission map governing direct signal attenuation, and $B_c$ represents the ambient backscattering of background light.


Traditional physical-model-based methods \cite{trad1, udcp} struggle to generalize across diverse aquatic environments due to their reliance on handcrafted priors. While Convolutional Neural Networks (CNNs) \cite{semi_uir, cnn2} provide robust data-driven alternatives, their static receptive fields fail to capture the long-range dependencies required to resolve spatially non-uniform degradation. To address this local bias, Vision Transformers (ViTs) \cite{vit, lsui, transformer2} leverage self-attention for global context, but their quadratic computational complexity renders them prohibitively expensive for high-resolution imagery. Consequently, State Space Models (SSMs) like Mamba \cite{mamba} have emerged as a highly efficient alternative, achieving global receptive fields with linear computational complexity. By framing sequence modeling as a continuous state update, SSMs achieve global receptive fields with linear computational complexity, leading to rapid adoption across various vision tasks \cite{PGMamba, ssm2}.

Despite their computational efficiency, adapting SSMs to the underwater domain presents a critical structural challenge: the loss of 2D geometric integrity during sequence scanning. To process images, SSMs flatten 2D spatial feature maps into 1D sequences. Standard SSMs then blindly propagate their hidden state along this scan trajectory without explicit awareness of physical object boundaries. In underwater scenes, which are characterized by sharp depth discontinuities, such as a foreground subject set against a heavily scattered background, this continuous propagation becomes detrimental. The network inevitably drags the latent state of the highly turbid background across the physical object boundary, resulting in feature smearing and the degradation of high-frequency edge details.

In this study, we propose AquaMamba, a novel architecture designed to address the complex optical realities of the underwater medium and the structural limitations of standard SSMs. Our contributions are as follows:

\begin{itemize}
    \item We present AquaMamba, a highly efficient state-space framework that integrates learnable edge-conditioned sequence modeling and hyper-network-driven feature modulation for residual learning.
    
    \item We propose the Learnable Edge-Conditioned State Space (LECSS) module, which modulates the SSM discretization step size with Laplacian priors, preserving sharp depth discontinuities and micro-textures. 

    \item We introduce a Dynamic Feature Modulation (DFM) block that dynamically conditions the latent feature representations on scene-specific physical priors using a hyper-network.
    
    \item We design the Latent Residual Estimation Block (LREB) to serve as a physics-guided mechanism driven by underwater optical formulation, estimating the physical degradation residual in the latent space.

    \item Extensive experiments across multiple benchmark datasets demonstrate that AquaMamba achieves state-of-the-art restoration while operating with lower computational complexity (FLOPs) than existing methods. 
\end{itemize}

%% file: sec/2_related_works.tex
\section{Related Works}
\label{sec:related_works}
\textbf{Traditional Methods.} Early UIE approaches rely on physical priors \cite{rw_trad_1} to estimate light propagation or model-free image processing, such as Retinex theory \cite{retinex} or multi-scale fusion \cite{rw_trad_3}. However, their reliance on manually established parameters often leads to poor generalization and unnatural color artifacts in diverse aquatic environments.

\textbf{CNNs and GANs.} Deep learning replaced manual priors with data-driven mappings. CNNs, such as UWCNN \cite{uwcnn, uwcnn2} and Semi-UIR \cite{semi_uir}, excel at extracting localized features across diverse water types. Concurrently, GAN-based frameworks \cite{gan_uie} and physics-guided variants like PUGAN \cite{pugan} leverage adversarial training to produce visually appealing restorations. Despite these advancements, the static, localized receptive fields of CNNs restrict their ability to correct long-range, non-uniform spatial distortions.

\textbf{Vision Transformers.} To capture these global dependencies, Vision Transformers (ViTs) \cite{lsui, transformer2} and transformer-based diffusion models \cite{transformer3} deploy self-attention mechanisms. While effective at attending to severe regional attenuation, their quadratic computational complexity with respect to spatial resolution renders them prohibitively expensive for high-resolution underwater deployment.

\textbf{State Space Models.} SSMs like Mamba \cite{mamba} have emerged as a linearly scalable alternative for global context modeling. In the UIE domain, WaterMamba \cite{waterMamba} utilizes omnidirectional selective scans, while SS-UIE \cite{ss_uie} deploys multi-scale cycle scans. Recently, D2Mamba \cite{D2Mamba} introduced heuristic-guided traverses to adaptively scan spatial features, and PGMamba \cite{PGMamba} integrates physical-model guidance to reconstruct the clear image in latent space. While dynamic scanning patterns improve context recovery, they introduce severe memory synchronization bottlenecks and inference latency, restricting real-time utility.

%% file: sec/4_methodology.tex
\begin{figure*}[t!] 
\centering
\includegraphics[width=\textwidth]{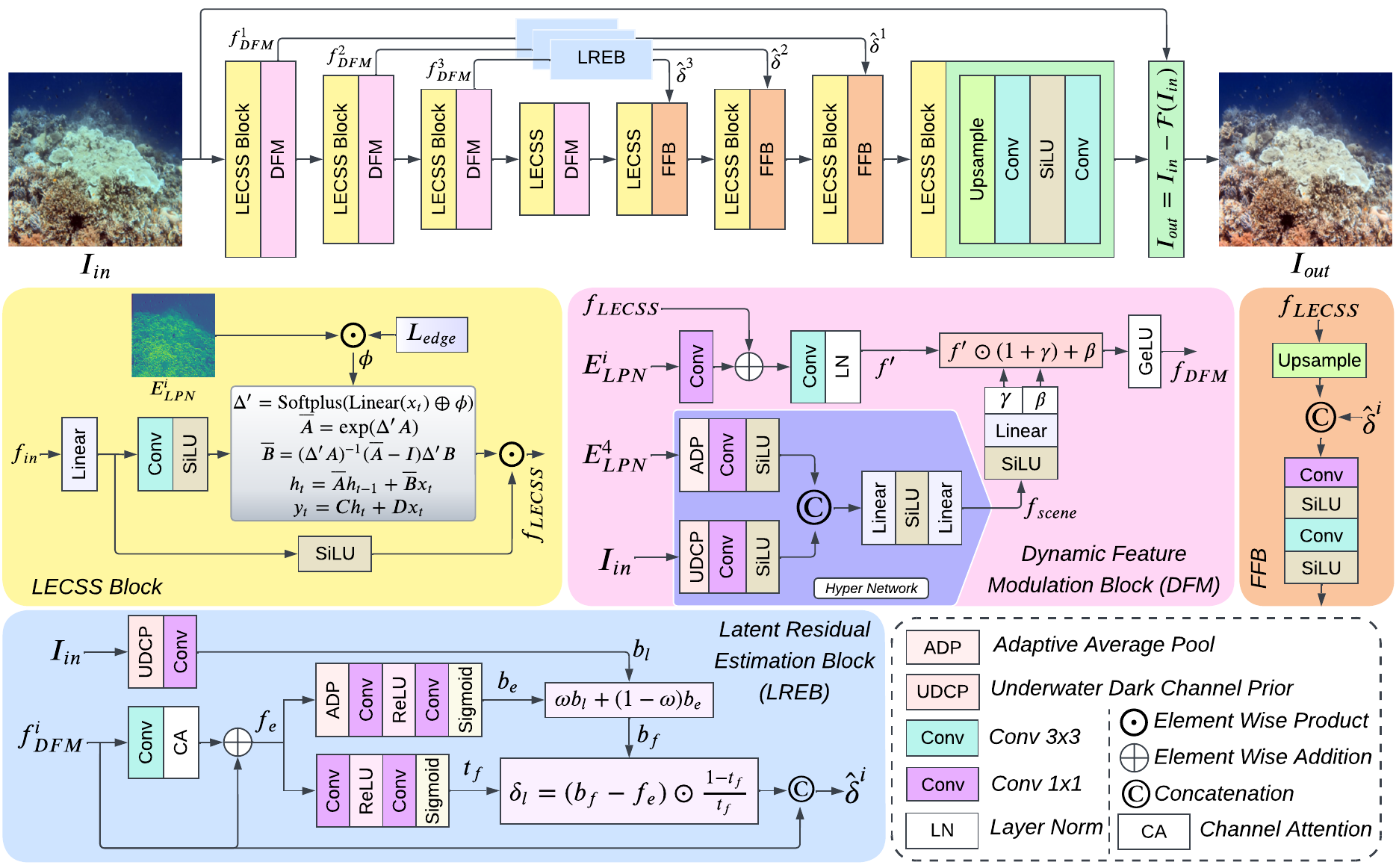} 
\caption{Overview of the proposed AquaMamba architecture.}
\label{fig:full_architecture}
\end{figure*}

\section{Methodology}
Figure \ref{fig:full_architecture} illustrates our AquaMamba network, built as a residual learning framework that directly estimates the degradation residual rather than the full image distribution. Given a degraded underwater input image $I_{in} \in \mathbb{R}^{3 \times H \times W}$, the network learns a mapping function $\mathcal{F}$ to predict the degradation residual $I_{res}$. The final enhanced image $I_{out}$ is obtained as:
\begin{equation}
    I_{out} = I_{in} - \mathcal{F}(I_{in})
\label{eq:2}
\end{equation}

AquaMamba follows a U-shaped encoder-decoder topology. Each encoder stage consists of a Learnable Edge-Conditioned State Space (LECSS) block followed by a Dynamic Feature Modulation (DFM) block to extract multi-scale hierarchical features. To bridge the encoder and decoder, these intermediate features are passed through Latent Residual Estimation Blocks (LREB) located within the skip connections, isolating physics-guided degradation residual at each spatial scale.
During decoding, features upsampled from the preceding stage are first processed by a LECSS block. Subsequently, a Feature Fusion Block (FFB) integrates these processed features with the corresponding LREB-refined skip connections. Finally, the terminal decoder stage replaces the FFB with a lightweight feed-forward network, projecting the aggregated latent representations back into the $\mathbb{R}^{3 \times H \times W}$ image space to output the final residual map.

\subsection{Learnable Edge-Conditioned State Space Block}
Standard State Space Models (SSMs) flatten 2D spatial features into 1D sequences, blindly propagating hidden states across structural boundaries. In highly scattering underwater environments, where degradation heavily blurs object boundaries, this continuous scanning homogenizes high-frequency gradients, smearing edges and destroying micro-textures. To resolve this, we propose the Learnable Edge-Conditioned State Space (LECSS) block, which leverages the selective mechanism of the Mamba architecture \cite{mamba}.

In a standard continuous-time SSM, the state transition is discretized using a step size parameter $\Delta$, yielding the discrete transition matrix $\bar{A} = \exp(\Delta A)$. As established in the original Mamba formulation, $\Delta$ acts as the primary control mechanism for information routing: a small $\Delta$ preserves the historical state matrix $h_{t-1}$, while a large $\Delta$ drives $\bar{A} \to 0$, effectively decaying the historical state and forcing the system to focus entirely on the current input token $x_t$.

Rather than allowing $\Delta$ to be learned purely from flattened 1D token variations, LECSS explicitly injects a  2D structural edge prior into the discretization process. The modulated step size is defined as:
\begin{equation}
    \phi = E_{LPN}^i \odot L_{edge}
\label{eq:3}
\end{equation}
\begin{equation}
    \Delta' = \text{Softplus}(\text{Linear}(x_t) \oplus \phi)
\label{eq:4}
\end{equation}

where \(E^i_{LPN}\) is a deterministic Laplacian prior computed from \(I_{in}\), while \(L_{edge}\) is a learnable parameter tensor across the four scanning directions. 
The parameters of \(\operatorname{Linear}(\cdot)\) are also learned during training, providing additional modulation of the SSM discretization.
Here, \(\phi\) and \(\Delta'\) are dynamically computed quantities, with \(\odot\) and \(\oplus\) denoting element-wise multiplication and addition, respectively.


We select the Laplacian prior as the structural edge prior for this mechanism because it acts as a computationally efficient high-pass filter, mathematically isolating physical edges while neutralizing low-frequency underwater degradations like heavy color casts and illumination gradients. Further, initializing $L_{edge}$ across the four scanning directions enables orientation-aware boundary reactions with near-zero computational overhead.

Using $\Delta'$, the continuous state parameters are discretized via the  zero-order hold (ZOH) rules following \cite{mamba}. Because the state matrix $A$ is initialized with negative values, when our prior $\phi$ detects a sharp physical boundary and produces a large positive spike in $\Delta'$, the term $\Delta' A$ becomes a large negative value. This forces the discrete transition matrix to exponentially decay ($\overline{A} \to 0$). Through this mechanism, LECSS acts as an anisotropic forget gate. It explicitly discards the historical hidden state at object boundaries, mathematically preventing spatial feature smearing.

\subsection{Dynamic Feature Modulation Block}
Underwater image degradation is highly non-uniform, dictated largely by specific water-type characteristics (e.g., oceanic blue, coastal green, or turbid environments). Consequently, dynamically calibrating the networks feature representations based on the scene improves restoration quality. For this, we propose the Dynamic Feature Modulation (DFM) block.

For multi-scale structural prior extraction, we decompose the degraded input image $I_{in}$ into a four-level Laplacian pyramid. This parameter-free operation isolates high-frequency structural edges from low-frequency illumination. For a given spatial scale $i$, the Laplacian structural prior $E_{LPN}^i \in \mathbb{R}^{3 \times H_i \times W_i}$ is computed as the residual between the current scale and its downsampled-upsampled reconstruction:
\begin{equation}
    E_{LPN}^i = I_{i} - \text{Up}(\text{Down}(I_{i}))
\label{eq:8}
\end{equation}
where $\text{Down}(\cdot)$ represents $2 \times 2$ average pooling and $\text{Up}(\cdot)$ denotes bilinear interpolation. This decomposition yields a hierarchical set of structural priors $\{E_{LPN}^1, E_{LPN}^2, E_{LPN}^3, E_{LPN}^4\}$ corresponding to the four encoder stages.

To capture a profile of the current scene, we utilize a lightweight hyper-network \cite{hypernetworks}. This network synthesizes a dynamic scene vector, $f_{scene}$, based on two distinct cues: $E_{LPN}^4$, which captures the low-frequency global illumination of the scene, and $I_{UDCP}$, which serves as a background light estimate derived from the UDCP prior \cite{udcp}.

The hypernetwork spatially collapses $E_{LPN}^4$ via adaptive average pooling and projects both cues through point-wise convolutions and SiLU activations. The resulting feature embeddings, $\phi_{LPN}$ and $\phi_{UDCP}$, are concatenated and processed by a multi-layer perceptron (MLP):
\begin{equation}
    f_{scene} = \text{MLP}(\text{Concat}(\phi_{LPN}, \phi_{UDCP}))
\label{eq:9}
\end{equation}
The resulting vector $f_{scene}$ serves as a dense representation of the specific aquatic environment. It is computed once for each scene and used in all four DFMs.

At each encoder stage $i$, the DFM jointly processes the corresponding Laplacian prior and features output by LECSS block to generate intermediate feature representation $f'$ as follows:
\begin{equation}
    f'_i = LN(\text{Conv}_{3\times3}(f_{LECSS}^i \oplus \text{Conv}_{1\times1}(E_{LPN}^i))) 
\label{eq:10}
\end{equation}
where $LN$ represents layer normalization and $\oplus$ represents element-wise addition.

The scene vector $f_{scene}$ is passed through a fully connected projection layer to generate dynamic, channel-wise scale ($\gamma$) and shift ($\beta$) parameters:
\begin{equation}
    [\gamma, \beta] = \mathbf{W}_p(\text{SiLU}(f_{scene}))
\label{eq:11}
\end{equation}
These parameters are spatially broadcasted and applied to the normalized features:
\begin{equation}
    f_{DFM}^i = \text{GELU} \left(f'_i\odot (1 + \gamma) + \beta \right)
\label{eq:12}
\end{equation}
where $\odot$ denotes element-wise multiplication. To ensure optimization stability, the weights and biases of the projection layer $\mathbf{W}_p$ are zero-initialized. This guarantees that the scale-and-shift operation behaves as an identity mapping at the start of training, allowing the core sequence modeling to stabilize before dynamic modulation intervenes.

\subsection{Latent Residual Estimation Block}
AquaMamba operates as a residual learning framework. To ground the network's representations in the physics of underwater light propagation, we introduce the Latent Residual Estimation Block (LREB). Rather than mapping degraded features to clear features entirely implicitly, this module utilizes a structurally constrained approximation inspired by the inverse of the classical underwater optical model to estimate the latent degradation residual.

The underwater imaging model (Eq. \ref{eq:1}), defines the degraded observation $I(x)$ as a combination of the clear latent image $J(x)$, the medium transmission map $t(x)$, and the global ambient background light $B$. Our framework seeks to isolate the physical degradation component $\delta = I(x) - J(x)$. By rearranging Eq. \ref{eq:1}, this degradation target is defined as:
\begin{equation}
    \delta = (B - I(x)) \frac{1 - t(x)}{t(x)}
\label{eq:13}
\end{equation}

The LREB embeds this physics-guided inductive bias directly into the network architecture. Given an input feature map $f_{DFM}^i$ from the encoder stage, the block calculates the latent degradation residual, $\delta_l$.

\textbf{Feature Pre-Refinement.} The raw encoded features are first processed through a $3 \times 3$ convolution and a Channel Attention (CA) layer. A local residual connection ensures stable gradient propagation: 
\begin{equation}
    f_e = \text{CA}(\text{Conv}_{3\times3}(f_{DFM}^i)) + f_{DFM}^i
\label{eq:14}
\end{equation}

\textbf{Latent Physics Calculation.} The refined feature $f_e$ and the original input image $I_{in}$ are then utilized to estimate the optical parameters within the latent space. Because backscatter characteristics vary drastically across water types, the network utilizes a dual-branch estimation. A  background light prior $b_l$ is extracted directly from the input image $I_{in}$ using the UDCP prior \cite{udcp} followed by a $1 \times 1$ convolution. Simultaneously, a local latent background $b_e$ is derived from $f_e$ via adaptive average pooling (ADP) and a convolutional bottleneck. These are dynamically fused using a learnable mixing factor $\omega$:
\begin{equation}
    b_f = \omega b_l + (1 - \omega) b_e
\label{eq:15}
\end{equation}

The transmission map is estimated from $f_e$ via a parallel spatial sequence of convolutions and a ReLU activation, bounded by a Sigmoid function:
\begin{equation}
    t_f = \sigma ( \text{Conv}_{1\times1} ( \text{ReLU}( \text{Conv}_{1\times1} (f_e) ) ) ) 
\label{eq:16}
\end{equation}
where $\sigma(\cdot)$ denotes the Sigmoid activation function. To prevent numerical instability in deeply occluded regions, transmission is bounded during implementation as $\max(t_f, 0.05)$.

With the physical parameters estimated, the network directly computes the latent degradation residual, matching the theoretical formulation of Eq. \ref{eq:13}:
\begin{equation}
    \delta_l = (b_f - f_e) \odot \frac{1 - t_f}{t_f}   
\label{eq:17}
\end{equation}
Finally, the LREB outputs a stacked representation, concatenating the physical degradation map $\delta_l$ with the original encoder feature $f_{DFM}^i$. This composite feature, denoted as $\hat{\delta}^i = \text{Concat}(f_{DFM}^i, \delta_l)$, serves as the physically-guided skip connection to the decoder.

\subsection{Feature Fusion Block}
To effectively integrate the degradation residual estimated by LREB into the reconstruction pipeline, we design the Feature Fusion Block (FFB). In the decoder stages, the FFB receives two inputs: the spatially aware features $f_{LECSS}$ from the current decoder block, and the composite physical skip feature $\hat{\delta}^i$.

First, $f_{LECSS}$ is spatially upsampled to match the resolution of the skip connection. These upsampled features are concatenated with $\hat{\delta}^i$ and projected through a $1 \times 1$ convolution followed by a SiLU activation. This bottleneck acts as a channel-wise fusion mechanism, leveraging the physically-guided degradation map to modulate the deep spatial features. This refines the network's overall estimation of the final degradation residual. Finally, a $3 \times 3$ convolution and SiLU activation locally refine the spatial structures, yielding the output feature $f_{FFB}^i$. This sequence of operations is formulated as:
\begin{equation}
    \hat{f}^i = \text{SiLU} ( \text{Conv}_{1\times1} ( \text{Concat}( \text{Up}(f_{LECSS}), \hat{\delta}^i ) ) )
\label{eq:18}
\end{equation}
\begin{equation}
    f_{FFB}^i = \text{SiLU} ( \text{Conv}_{3\times3} (\hat{f}^i)) 
\label{eq:19}
\end{equation}

\input{sec/table}

\subsection{Loss Function}
The training of AquaMamba is supervised by a composite objective function designed to decouple and independently optimize color fidelity, structural integrity, and perceptual realism. We employ a dynamic weighting strategy synchronized with the learning rate scheduler. The total loss is formulated as:
\begin{equation}
\mathcal{L}_{total} = w_{L_1}. \mathcal{L}_{1} + w_{ssim}. \mathcal{L}_{SSIM} + w_{con}. \mathcal{L}_{con}
\label{eq:20}
\end{equation}


\textbf{Contrastive Loss ($\mathcal{L}_{con}$):} To prevent texture hallucination, we employ a standard feature-space contrastive loss as implemented in \cite{contrastivelearning}. Utilizing a pre-trained VGG-19 network, this objective pulls the latent representation of the enhanced image closer to the clear ground truth while pushing it away from the degraded input. We compute layer-wise $L_1$ distances for both positive and negative pairs across five hierarchical activation blocks, using exponential weighting (\(\omega_i \in \{1/32, 1/16, 1/8, 1/4, 1.0\}\)) to emphasize deep semantic alignment over low-level textures.

\textbf{SGDR-Synchronized Weighting Curriculum:} Static loss weighting often traps models in suboptimal local minima. We circumvent this by synchronizing our fidelity weights ($w_{L_1}, w_{ssim}$) to our Stochastic Gradient Descent with Warm Restarts (SGDR) optimizer cycles, while keeping the perceptual anchor frozen at $w_{con} = 0.1$:
\begin{itemize}
\item \textbf{Cycle 1 (Epochs 0--24):} $w_{L_1} = 0.8, w_{ssim} = 0.2$. $L_1$ heavily dominates to rapidly establish the global color mapping and spatial layout.
\item \textbf{Cycle 2 (Epochs 25--64):} $w_{L_1} = 0.5, w_{ssim} = 0.5$. Weights are balanced following the first restart to equally refine pixels and structural boundaries.
\item \textbf{Cycle 3 (Epochs 65--145):} $w_{L_1} = 0.2, w_{ssim} = 0.8$. With macro-structure converged, SSIM dominates the final cycle, forcing the optimizer into a deep local minimum that maximizes micro-texture sharpness and perceptual quality.
\end{itemize}

%% file: sec/table.tex
\begin{table*}[!ht]
\centering
\caption{Quantitative results on four benchmark datasets. Red and yellow backgrounds denote the best and second best results, respectively.}
\label{tab:main_comparison}

\renewcommand{\arraystretch}{1.15}
\setlength{\tabcolsep}{3.2pt}

\resizebox{\textwidth}{!}{
\begin{tabular}{l | c|cccc|cccc|cccc|cc|c|c|c}
\toprule
\cmidrule(lr){3-16}
\multirow{2}{*}{\textbf{Model}} &
\multirow{2}{*}{\textbf{Venue}} &
\multicolumn{4}{c|}{\textbf{UFO-120}} &
\multicolumn{4}{c|}{\textbf{LSUI}} &
\multicolumn{4}{c|}{\textbf{UIEB}} &
\multicolumn{2}{c|}{\textbf{C60}} &
\multirow{2}{*}{\textbf{Runtime (ms)}$\downarrow$} &
\multirow{2}{*}{\textbf{Params (M)}$\downarrow$} &
\multirow{2}{*}{\textbf{FLOPs (G)}$\downarrow$} \\
\cmidrule(lr){3-6}
\cmidrule(lr){7-10}
\cmidrule(lr){11-14}
\cmidrule(lr){15-16}
& &
SSIM $\uparrow$ & PSNR $\uparrow$ & LPIPS $\downarrow$ & FSIM $\uparrow$ &
SSIM $\uparrow$ & PSNR $\uparrow$ & LPIPS $\downarrow$ & FSIM $\uparrow$ &
SSIM $\uparrow$ & PSNR $\uparrow$ & LPIPS $\downarrow$ & FSIM $\uparrow$ &
NIQE $\downarrow$ & BRISQUE $\downarrow$ &
& & \\
\midrule


NU2Net      & AAAI'23 & 0.674 & 16.272 & 0.285 & 0.842 &
0.889 & 25.328 & 0.108 & 0.951 &
\cellcolor{secondcolor}\textbf{0.907} & 22.633 & 0.100 & 0.949 &
5.920 & 23.804 &
\cellcolor{bestcolor}\textbf{6.350} & 3.15 & 10.456 \\

Semi-UIR    & CVPR'23 & 0.802 & 23.15 & 0.158 & 0.921 &
0.883 & 24.87 & 0.118 & 0.946 &
0.821 & 16.336 & 0.157 & 0.932 &
6.659 & 29.812 &
49.3 & 1.675 & 39.9090 \\

WaterMamba  & Arxiv'24 & 0.808 & 23.484 & \cellcolor{bestcolor}\textbf{0.148} &0.922 &
0.877 & 23.463 & 0.134 & 0.937 &
0.88 & 19.439 & 0.093 & 0.932 &
6.177 & \cellcolor{bestcolor}\textbf{19.112} &
73.04 & 4.22 & 9.293 \\

SS-UIE      & AAAI'25 & 0.716 & 19.682 & 0.209 & 0.861 &
0.816 & 19.093 & 0.270 & 0.892 &
0.790 & 17.635 & 0.258 & 0.864 &
6.833 & 29.838 &
71.39 & 20.63 & 15.145 \\

PhaseFormer & WACV'25 & 0.763 & 22.917 & 0.179 & 0.918 &
0.902 & 25.726 & \cellcolor{secondcolor}\textbf{0.102} & 0.956 &
0.888 & 21.743 & 0.121 & 0.938 &
6.629 & \cellcolor{secondcolor}\textbf{19.904} &
87.95 & 1.78 & 14.120 \\

D2Mamba     & WACV'26 & 0.830 & 24.150 & 0.181 & 0.928 &
0.902 & \cellcolor{secondcolor}\textbf{25.839} & 0.112 & 0.943 &
0.904 & \cellcolor{secondcolor}\textbf{22.958} & 0.089 & \cellcolor{secondcolor}\textbf{0.955} &
6.651 & 25.170 &
80.01 & \cellcolor{secondcolor}\textbf{0.794} & 7.83 \\

PG-Mamba    & AAAI'26 & \cellcolor{secondcolor}\textbf{0.836} & \cellcolor{secondcolor}\textbf{25.372} & 0.171 & \cellcolor{bestcolor}\textbf{0.941} &
0.873 & 22.358 & \cellcolor{bestcolor}\textbf{0.095} & \cellcolor{secondcolor}\textbf{0.960} &
0.875 & 19.102 & 0.129 & 0.931 &
6.199 & 21.741 &
89.35 & 4.61 & 14.852 \\

WWE-UIE     & WACV'26 & 0.786 & 22.557 & 0.174 & 0.911 &
\cellcolor{secondcolor}\textbf{0.919} & 24.320 & 0.132 & 0.943 &
0.898 & 20.587 & 
\cellcolor{bestcolor}\textbf{0.083} & 0.946 &
\cellcolor{secondcolor}\textbf{5.877} & 20.550 &
\cellcolor{secondcolor}\textbf{15.55} & \cellcolor{bestcolor}\textbf{0.734} & \cellcolor{secondcolor}\textbf{6.373} \\


Ours        & - & \cellcolor{bestcolor}\textbf{0.860} & \cellcolor{bestcolor}\textbf{27.226} & \cellcolor{secondcolor}\textbf{0.153} & \cellcolor{secondcolor}\textbf{0.931} &
\cellcolor{bestcolor}\textbf{0.932} & \cellcolor{bestcolor}\textbf{28.617} & 0.106 & \cellcolor{bestcolor}\textbf{0.969} &
\cellcolor{bestcolor}\textbf{0.915} & \cellcolor{bestcolor}\textbf{23.3} & \cellcolor{secondcolor}\textbf{0.085} & \cellcolor{bestcolor}\textbf{0.957} &
\cellcolor{bestcolor}\textbf{5.704} & 
20.274 &
32.95 & 4.85 & \cellcolor{bestcolor}\textbf{6.231} \\

\bottomrule
\end{tabular}
}
\end{table*}


%% file: sec/comparision_images.tex
\begin{figure*}[!t]
\centering
\setlength{\tabcolsep}{1pt} 
\renewcommand{\arraystretch}{0.5}
\begin{tabular}{c c c c c c c c c c c}

\includegraphics[width=0.087\textwidth]{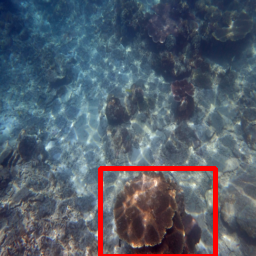} &
\includegraphics[width=0.087\textwidth]{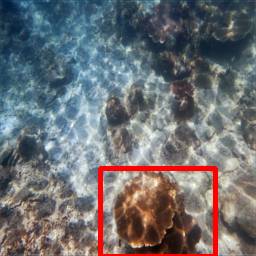} &
\includegraphics[width=0.087\textwidth]{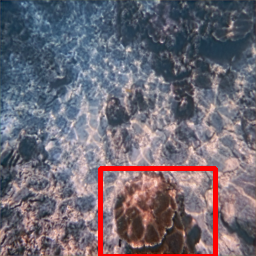} &
\includegraphics[width=0.087\textwidth]{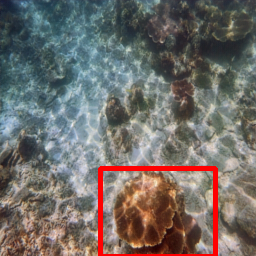} &
\includegraphics[width=0.087\textwidth]{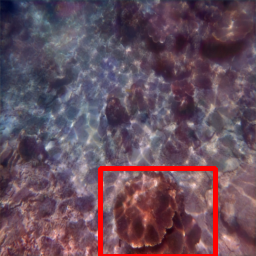} &
\includegraphics[width=0.087\textwidth]{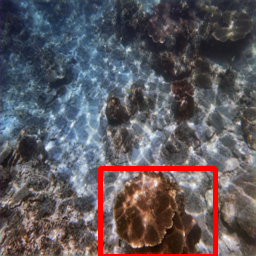} &
\includegraphics[width=0.087\textwidth]{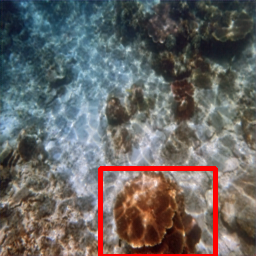} &
\includegraphics[width=0.087\textwidth]{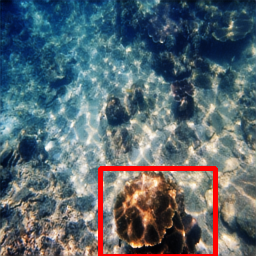} &
\includegraphics[width=0.087\textwidth]{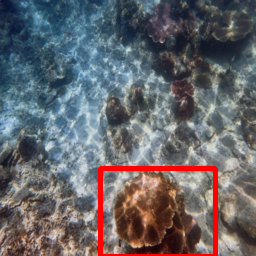} &
\includegraphics[width=0.087\textwidth]{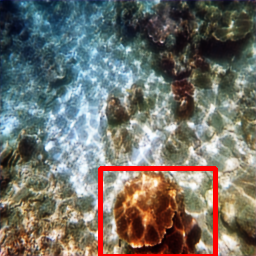} &
\includegraphics[width=0.087\textwidth]{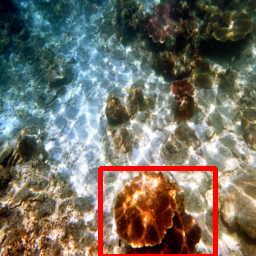} \\

\includegraphics[width=0.087\textwidth]{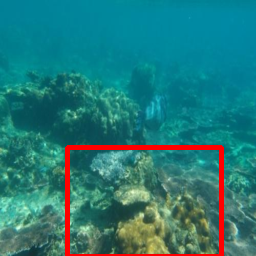} &
\includegraphics[width=0.087\textwidth]{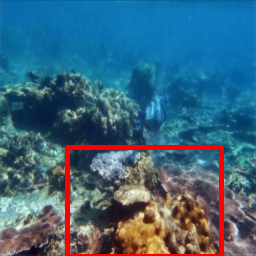} &
\includegraphics[width=0.087\textwidth]{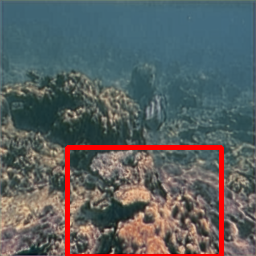} &
\includegraphics[width=0.087\textwidth]{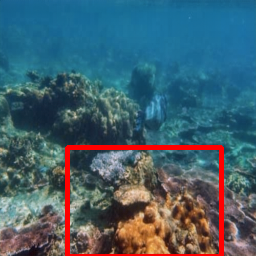} &
\includegraphics[width=0.087\textwidth]{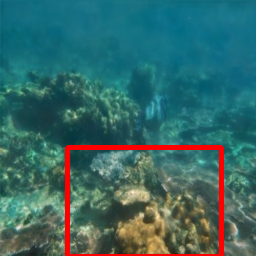} &
\includegraphics[width=0.087\textwidth]{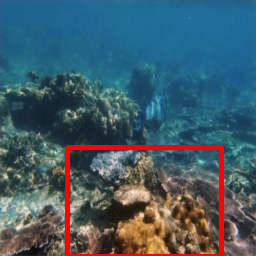} &
\includegraphics[width=0.087\textwidth]{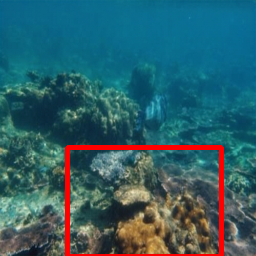} &
\includegraphics[width=0.087\textwidth]{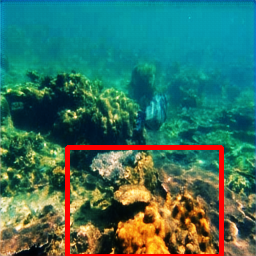} &
\includegraphics[width=0.087\textwidth]{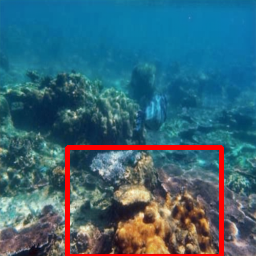} &
\includegraphics[width=0.087\textwidth]{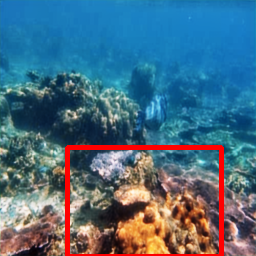} &
\includegraphics[width=0.087\textwidth]{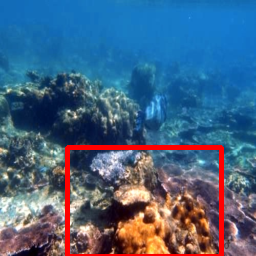} \\

\includegraphics[width=0.087\textwidth]{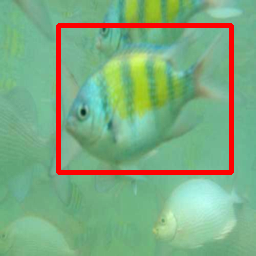} &
\includegraphics[width=0.087\textwidth]{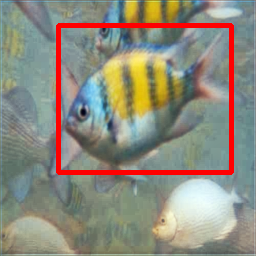} &
\includegraphics[width=0.087\textwidth]{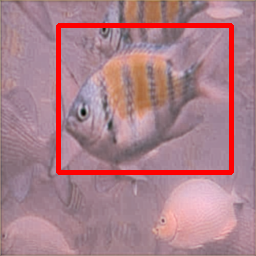} &
\includegraphics[width=0.087\textwidth]{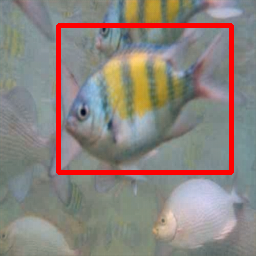} &
\includegraphics[width=0.087\textwidth]{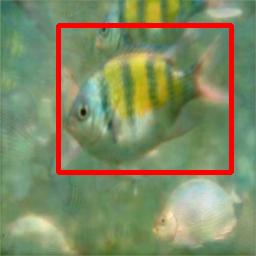} &
\includegraphics[width=0.087\textwidth]{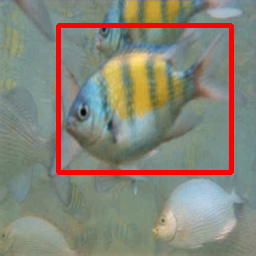} &
\includegraphics[width=0.087\textwidth]{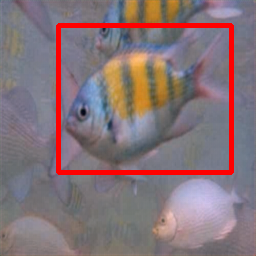} &
\includegraphics[width=0.087\textwidth]{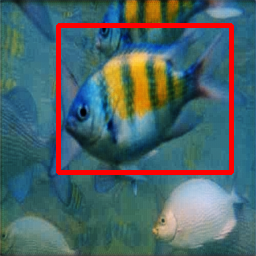} &
\includegraphics[width=0.087\textwidth]{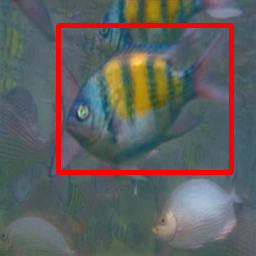} &
\includegraphics[width=0.087\textwidth]{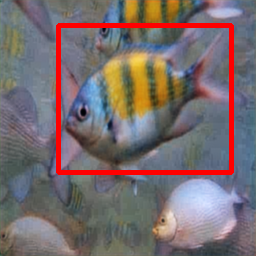} &
\includegraphics[width=0.087\textwidth]{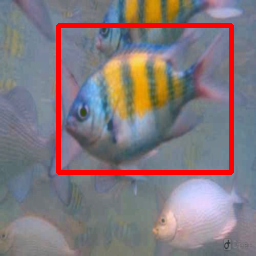} \\

\includegraphics[width=0.087\textwidth]{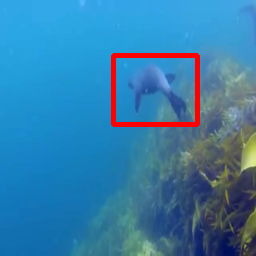} &
\includegraphics[width=0.087\textwidth]{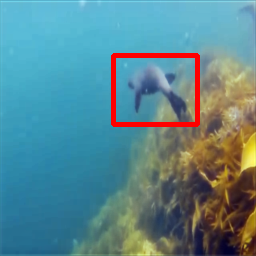} &
\includegraphics[width=0.087\textwidth]{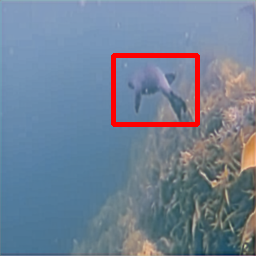} &
\includegraphics[width=0.087\textwidth]{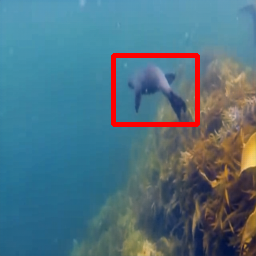} &
\includegraphics[width=0.087\textwidth]{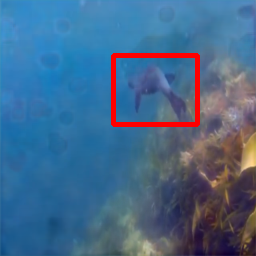} &
\includegraphics[width=0.087\textwidth]{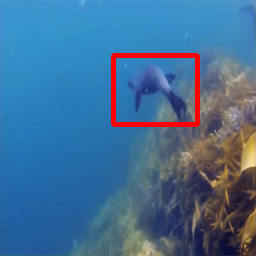} &
\includegraphics[width=0.087\textwidth]{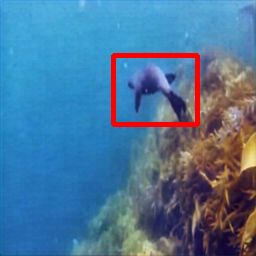} &
\includegraphics[width=0.087\textwidth]{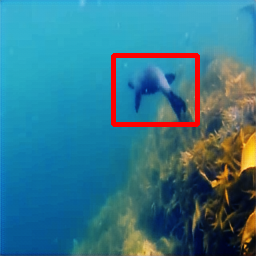} &
\includegraphics[width=0.087\textwidth]{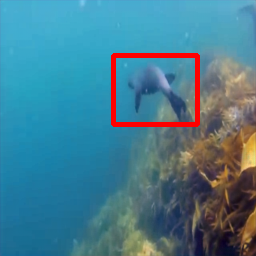} &
\includegraphics[width=0.087\textwidth]{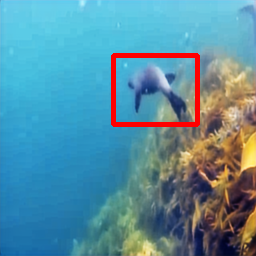} &
\includegraphics[width=0.087\textwidth]{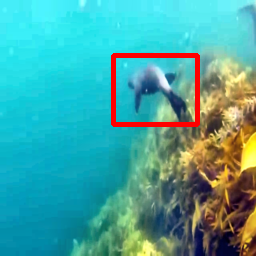} \\[1mm]

{\scriptsize Input} &
{\scriptsize NU2Net} &
{\scriptsize Semi-UIR} &
{\scriptsize WaterMamba} &
{\scriptsize SS-UIE} &
{\scriptsize PhaseFormer} &
{\scriptsize PG-Mamba} &
{\scriptsize D2Mamba} &
{\scriptsize WWE-UIE} &
{\scriptsize Ours} &
{\scriptsize GT}

\end{tabular}
\caption{Qualitative comparison of underwater image enhancement methods.}
\label{fig:qualitative_results}
\end{figure*}

%% file: sec/5_experiments.tex
\section{Experiments}
\subsection{Implementation Details}
The proposed model was implemented in PyTorch and was trained and evaluated on a single NVIDIA Tesla T4 GPU. All input images and their corresponding ground truths were resized to $256 \times 256$ pixels. The AdamW \cite{adamW} optimizer was used with initial learning rate set to $1 \times 10^{-4}$ and a weight decay of $1 \times 10^{-4}$. The learning rate was governed by a composite scheduling strategy synchronized with our loss weighting curriculum. Training commenced with a 5-epoch linear warmup, scaling the learning rate from a minimum of $1 \times 10^{-6}$ to $1 \times 10^{-4}$. Following this warmup phase, the learning rate was decayed using a cosine annealing schedule with warm restarts (SGDR) \cite{SGDR}. The scheduler was configured with an initial restart cycle of 20 epochs ($T_0 = 20$), a cycle multiplier of 2 ($T_{mult} = 2$) and a minimum learning rate floor of $1 \times 10^{-6}$. The model was trained for 145 epochs with the batch size set to 4.

\subsection{Datasets}
To comprehensively evaluate AquaMamba's performance in diverse underwater environments, we selected UFO-120 \cite{ufo120}, LSUI \cite{lsui} and UIEB \cite{uieb} datasets as testing benchmarks. UFO-120 contains 1620 paired images with corresponding ground truths, of which 1500 pairs were used for training, and 120 were set aside for testing. LSUI consists of 4279 paired images with ground truths, which were split into 3879 training images and 400 testing images. UIEB contains 890 full-reference images, of which 800 were used for training and 90 were used for testing. We also evaluate the UIEB pre-trained model on C60, a non-reference subset of UIEB with 60 real-world images. 

\subsection{Comparison Methods}
To validate AquaMamba's performance, we compare it to eight recent state-of-the-art UIE methods: NU2Net \cite{nu2net}, Semi-UIR \cite{semi_uir}, WaterMamba \cite{waterMamba}, SS-UIE \cite{ss_uie}, PhaseFormer \cite{PhaseFormer}, D2Mamba \cite{D2Mamba}, PG-Mamba \cite{PGMamba} and WWE-UIE \cite{wwe_uie}. To ensure a fair comparison, we retrained all baselines from their official implementations using each method's published architecture and training configuration, unified under an identical data pipeline and train/test split.

\subsection{Evaluation Metrics}
To assess restoration quality, we use PSNR, SSIM \cite{ssim}, FSIM \cite{fsim}, and LPIPS \cite{lpips} for full-reference datasets. PSNR measures pixel-level reconstruction fidelity, while SSIM and FSIM evaluate the preservation of structural integrity and low-level feature similarity, respectively. To account for human-centric visual perception, LPIPS computes deep-feature distances. For non-reference evaluation, we adopt NIQE \cite{niqe} and BRISQUE \cite{brisque}, which quantify distortion and naturalness by measuring spatial deviations from the statistical distributions of natural scenes. 

\subsection{Quantitative Evaluation}
Table \ref{tab:main_comparison} compares AquaMamba with eight recent state-of-the-art UIE methods across four benchmark datasets. On the UFO120 dataset, our model outperforms competing methods, achieving PSNR of 27.226 (a +1.85 dB increase over the second-best method) and an SSIM of 0.86 (an increase of +0.024 over the next best method), indicating its superior effectiveness in recovering fine structural details. On LSUI, AquaMamba secures the top performance with a PSNR of 28.617, outperforming the strongest baseline, D2Mamba, by +2.77 dB, and achieving 0.932 SSIM. For the UIEB dataset, our method shows substantial gains with a 0.915 SSIM and 23.3 dB PSNR. Furthermore, in non-reference evaluations on the C60 dataset, AquaMamba achieves strong overall performance, ranking first in NIQE (5.704) and scoring competitive results on BRISQUE (20.274). 

AquaMamba achieves the lowest computational complexity among Mamba-based approaches at 6.231 GFLOPs. This surpasses some localized CNN baselines, reduces computational overhead by 1.6 GFLOPs compared to D2Mamba, and requires less than half the computational workload of PG-Mamba. Furthermore, with an inference latency of just 32.95 ms, it executes over twice as fast as PG-Mamba, D2Mamba, and WaterMamba. 

\subsection{Qualitative Evaluation}
Figure \ref{fig:qualitative_results} presents visual comparisons on representative scenes from the UIEB dataset. Competing methods frequently struggle with severe color distortion, residual aquatic haze, and unnatural contrast shifts. For instance, Semi-UIR consistently introduces an artificial purplish color cast, while SS-UIE, PhaseFormer, and PG-Mamba fail to fully compensate for spectral absorption, leaving a heavy greenish-blue veil over the scenes. While D2Mamba and WWE-UIE improve overall visibility, they tend to leave residual haze or produce unnatural artifacts. In contrast, our method effectively eliminates the complex underwater color cast while recovering vibrant tones. Driven by our LECSS module, AquaMamba successfully restores sharp structural details and crisp object boundaries, such as the fine textures of the coral reef and the distinct patterns on the foreground fish. These visual improvements confirm our quantitative gains, demonstrating that AquaMamba achieves superior perceptual realism and physical accuracy across diverse underwater conditions.

\begin{figure}[t]
\centering
\includegraphics[width=\columnwidth]{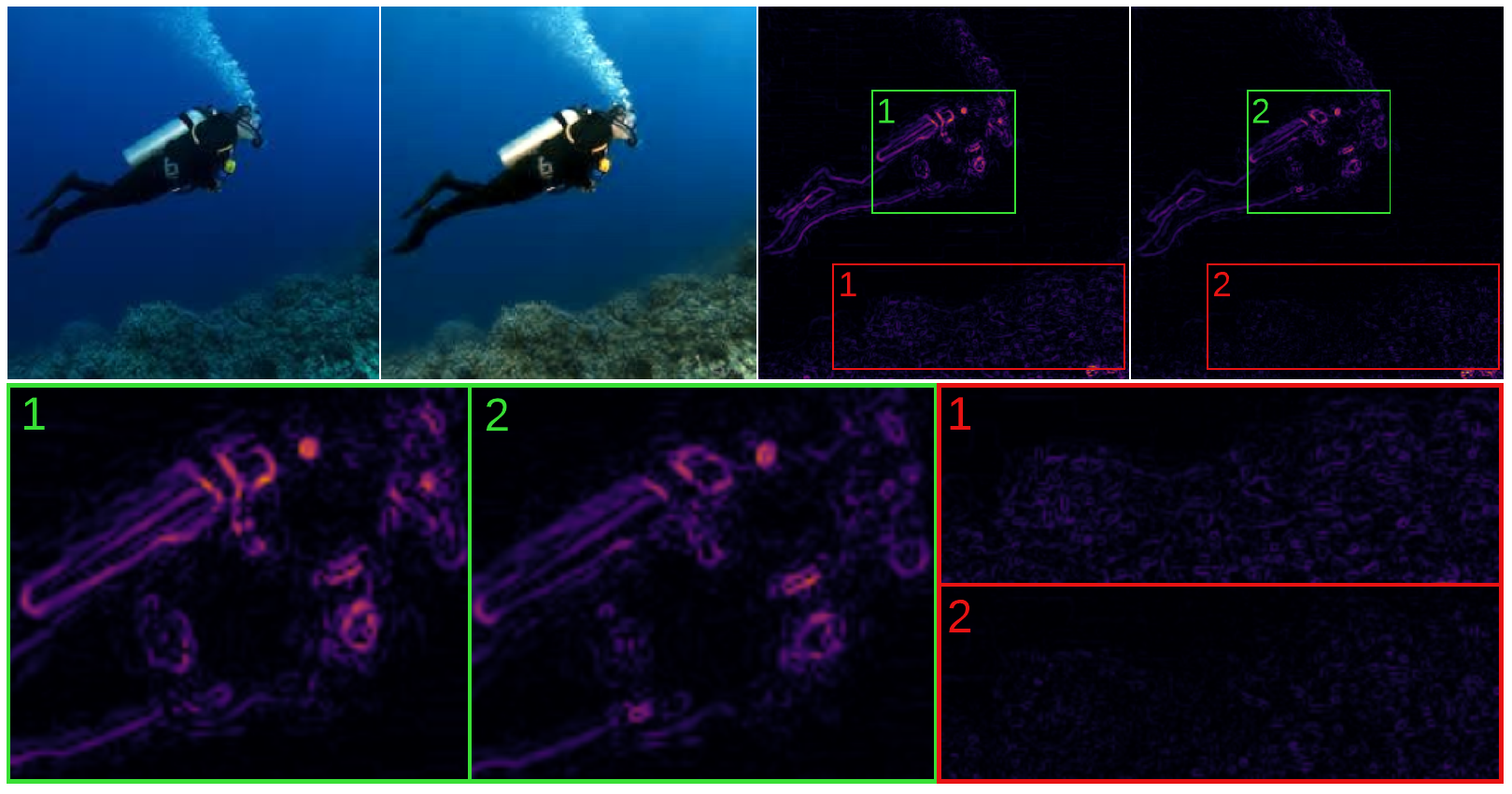} 
\caption{Visual ablation of the LECSS module via Sobel edge error maps. Columns (left to right): Degraded Input, Ground Truth, Without LECSS, With LECSS. Warmer colors indicate higher structural deviation. The baseline SSM (Col 3) exhibits severe spatial smearing at object boundaries. The integration of the LECSS block (Col 4) effectively suppresses this distortion, preserving high-frequency structural discontinuities.}
\label{fig:lecss_fig}
\end{figure}

\subsection{Ablation Study}
\textbf{Overall Ablation Study.} 
To validate our architectural contributions, we evaluate all architectural configurations on the UIEB dataset. As shown in Table \ref{tab:overall_ablation}, the baseline model achieves a PSNR of 22.43, SSIM of 0.8908 and FSIM of 0.9324, the inclusion of DFM and LECSS blocks provides consistent performance gains. With further addition of LREB, we achieve the top scores, demonstrating optimal synergy between components. Notably, the removal of LECSS leads to a drop of 0.47 in PSNR and 0.01 in SSIM, highlighting its role in high-frequency edge preservation, as seen in Figure \ref{fig:lecss_fig}.

\begin{table}[h]
\centering
\caption{Overall Ablation Study.}
\label{tab:overall_ablation}

\resizebox{\columnwidth}{!}{
\begin{tabular}{cccc|cccc}
\hline
\textbf{Base} & \textbf{DFM} & \textbf{LECSS} & \textbf{LREB} & \textbf{PSNR} $\uparrow$ & \textbf{SSIM} $\uparrow$ & \textbf{LPIPS} $\downarrow$ & \textbf{FSIM} $\uparrow$ \\ \hline
\checkmark    &               &                &               & 22.4375        & 0.8908         & 0.1123          & 0.9324         \\
\checkmark    & \checkmark    &                &               & 22.6501        & 0.8976         & 0.1087          & 0.9389         \\
\checkmark    & \checkmark    & \checkmark     &               & 22.9450        & 0.9081         & 0.1032          & 0.9533         \\
\checkmark    & \checkmark    &                & \checkmark    & 22.8262        & 0.9042         & 0.1051          & 0.9420         \\
\checkmark    &               & \checkmark     & \checkmark    & 23.0110        & 0.9125         & 0.0938          & 0.9547         \\ \hline
\checkmark    & \checkmark    & \checkmark     & \checkmark    & \textbf{23.3005} & \textbf{0.9147} & \textbf{0.0846} & \textbf{0.9569} \\ \hline
\end{tabular}%
} 
\end{table}

\begin{table}[h]
\centering
\footnotesize
\caption{Ablation of DFM block hyper-network inputs.}
\label{tab:component_ablation}

\resizebox{0.8\columnwidth}{!}{
\begin{tabular}{l|ccc}
\hline
\textbf{Prior} & \textbf{PSNR} $\uparrow$ & \textbf{SSIM} $\uparrow$ & \textbf{FSIM} $\uparrow$ \\ \hline
-                 & 23.0110                  & 0.9125                  & 0.9547                  \\
UDCP              & 23.1032                  & 0.9141                  & \textbf{0.9574}         \\ \hline
UDCP + LPN        & \textbf{23.3005}         & \textbf{0.9147}         & 0.9569                  \\ \hline
\end{tabular}%
}
\end{table}

\textbf{DFM Block Ablation.} Table \ref{tab:component_ablation} ablates the input priors for the DFM block hyper-network, demonstrating that integrating physical guidance is crucial for optimal restoration. While introducing the UDCP prior alone maximizes high-frequency edge preservation with a peak FSIM of 0.9574, synergistically combining UDCP with the LPN prior achieves the best overall performance, reaching a top PSNR of 23.3005 and SSIM of 0.9147. 

\begin{table}[t]
\centering
\footnotesize
\caption{Quantitative evaluation of (a) different loss function configurations and (b) learning rate scheduling strategies}
\label{tab:combined_ablations}

\resizebox{\columnwidth}{!}{
\begin{tabular}{ccc|ccc}
\hline
\multicolumn{6}{c}{\textbf{(a) Loss Function Ablation}} \\ \hline
\textbf{$\mathcal{L}_1$} & \textbf{$\mathcal{L}_{\text{SSIM}}$} & \textbf{$\mathcal{L}_{\text{con}}$} & \textbf{PSNR} $\uparrow$ & \textbf{SSIM} $\uparrow$ & \textbf{FSIM} $\uparrow$ \\ \hline
\checkmark &            &            & 22.7770          & 0.9015          & 0.9478          \\
\checkmark & \checkmark &            & 22.9100          & 0.9112          & 0.9551          \\
\checkmark & \checkmark & \shortstack{\checkmark \\ \scriptsize($w=0.10$)} & \textbf{23.3005} & \textbf{0.9147} & 0.9569          \\
\checkmark & \checkmark & \shortstack{\checkmark \\ \scriptsize($w=0.05$)} & 22.8900          & 0.9144          & \textbf{0.9582} \\ \hline \hline

\multicolumn{6}{c}{\textbf{(b) Scheduler Ablation}} \\ \hline
\multicolumn{3}{l|}{\textbf{Scheduler Strategy}}               & \textbf{PSNR} $\uparrow$ & \textbf{SSIM} $\uparrow$ & \textbf{FSIM} $\uparrow$ \\ \hline
\multicolumn{3}{l|}{Standard CosineLR}                       & 23.0274          & 0.9144          & 0.9566          \\
\multicolumn{3}{l|}{\textbf{SGDR (Ours)}}                      & \textbf{23.3005} & \textbf{0.9147} & \textbf{0.9569}          \\ \hline
\end{tabular}%
}
\end{table}

Table \ref{tab:combined_ablations} (a) ablates the individual components of our composite training objective. Optimizing the network solely with $\mathcal{L}_1$ loss establishes a baseline performance of 22.7770 dB PSNR and 0.9015 SSIM. Incorporating the structural $\mathcal{L}_{\text{SSIM}}$ term predictably enhances spatial fidelity. Substantial improvements are realized upon introducing the contrastive loss component ($\mathcal{L}_{\text{con}}$). We observe a clear performance trade-off governed by the contrastive weight ($w$): setting $w=0.10$ achieves the optimal balance for global restoration, reaching the absolute peak PSNR of 23.3005 dB and an SSIM of 0.9147. Conversely, reducing the weight to $w=0.05$ marginally maximizes fine-grained feature similarity (FSIM of 0.9582) but incurs a noticeable cost to overall pixel fidelity (PSNR drops to 22.89 dB). 


Table \ref{tab:combined_ablations} (b) evaluates our learning rate scheduling strategy, validating the use of SGDR synchronized with our loss component weighting curriculum. A standard CosineLR schedule plateaus at a baseline PSNR of 23.0274 dB. By transitioning to our synchronized SGDR approach, the periodic learning rate restarts effectively prevent the network from converging into suboptimal local minima dominated by any single loss term. This strategy yields a substantial performance boost, elevating the PSNR to 23.3005. This significant +0.27 dB improvement, alongside consistent gains in both SSIM and FSIM, demonstrates that our dynamic scheduling strategy optimally navigates the complex loss landscape introduced by our composite objective.

\section{Downstream Application}
\begin{figure}[t]
\centering
\includegraphics[width=0.7\columnwidth]{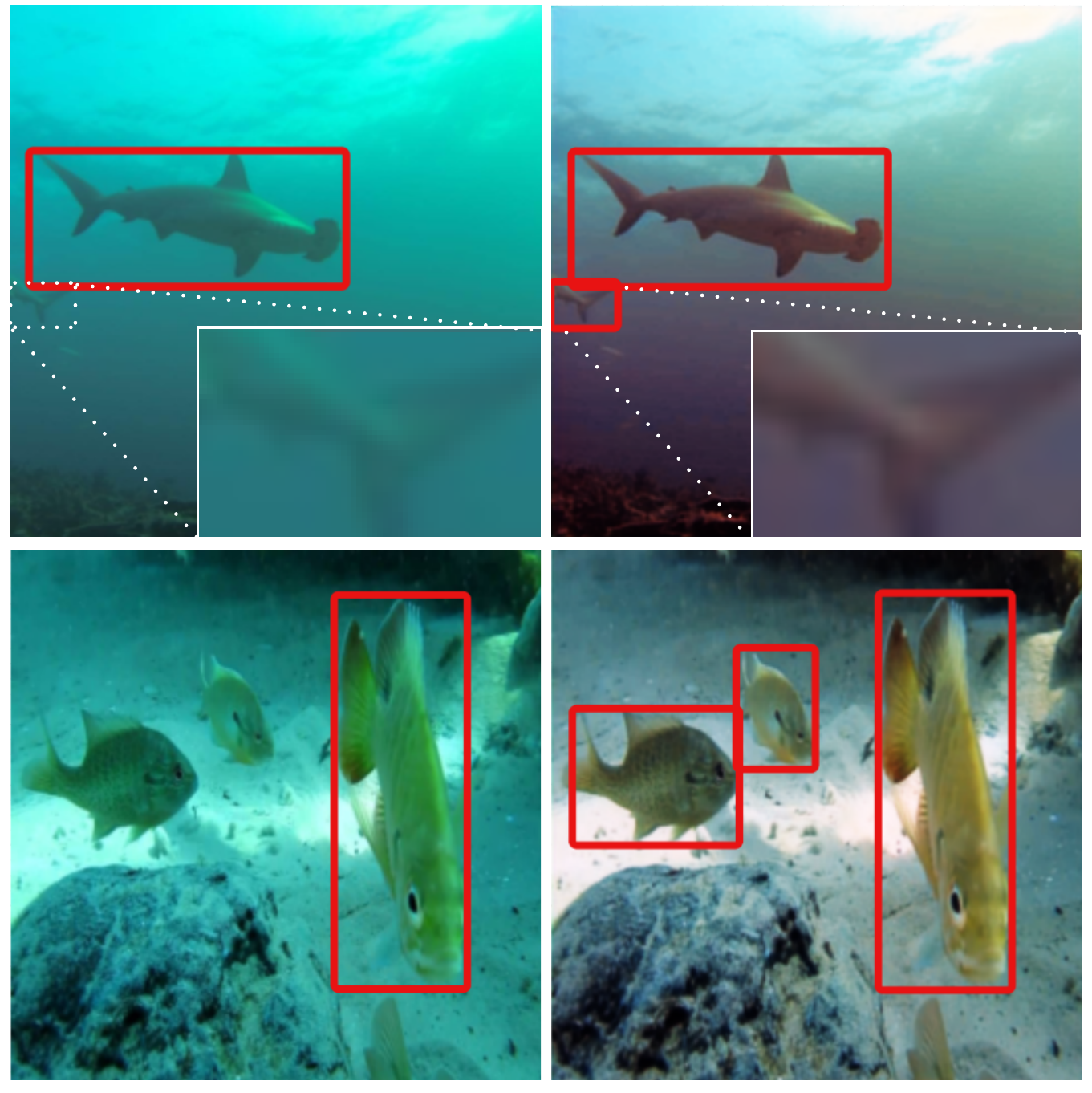}
\caption{Qualitative object detection results on degraded input (left) and AquaMamba output (right) using YOLOv26.}
\label{fig:yolo_qualitative_results}
\end{figure}

To validate that AquaMamba recovers semantically meaningful features, we evaluate its impact on downstream object detection. We fine-tune the YOLOv26 detector \cite{yolov26} on the Aquarium Combined dataset \cite{aquarium} and evaluate its generalization capability on 100 challenging, manually annotated instances from the UIEB test set and C60 dataset. As illustrated in Figure \ref{fig:yolo_qualitative_results}, degradation in the raw imagery causes the detector to miss subjects in the foreground and those obscured by the degradation. By restoring structural edges and physical color fidelity, AquaMamba recovers these lost semantic cues. Overall, detection on dehazed AquaMamba output increases mAP@50 by 35.23\% relative to degraded input, confirming that our physics-guided restoration directly benefits high-level perception tasks.

\section{Conclusion}
In this paper, we introduced AquaMamba, a highly efficient architecture that reframes underwater image enhancement as a physics-guided residual learning problem. To overcome the structural limitations of continuous 1D scanning, we proposed the Learnable Edge-Conditioned State Space (LECSS) block, which injects spatial priors to preserve sharp depth discontinuities and prevent feature smearing. Furthermore, our framework integrates a Latent Residual Estimation Block (LREB) to compute a physics-guided inductive bias, alongside a Dynamic Feature Modulation (DFM) module to adaptively calibrate features to scene-specific environments. Extensive experiments on multiple benchmarks demonstrate that AquaMamba outperforms existing state-of-the-art methods while establishing a new standard for computational efficiency, requiring just 6.23 GFLOPs and achieving a sub-35ms inference latency.